\documentclass[10pt,twocolumn,letterpaper]{article}

\usepackage[pagenumbers]{cvpr} 

\usepackage{amsmath}	
\usepackage{amssymb}	
\usepackage{booktabs}
\usepackage{times}
\usepackage{microtype}
\usepackage{epsfig}
\usepackage{caption}
\usepackage{placeins}
\usepackage{color, colortbl}
\usepackage{enumitem}
\usepackage{tabularx}
\usepackage{xstring}
\usepackage{multirow}
\usepackage{xspace}
\usepackage{subcaption}
\usepackage{xcolor}
\usepackage[hang,flushmargin]{footmisc}

% ...

\newcommand{\RV}[1]{{%
    \textbf{%
        \ifstrequal{#1}{1}{\textcolor{red}{R#1}}{%
        \ifstrequal{#1}{2}{\textcolor{blue}{R#1}}{%
        \ifstrequal{#1}{3}{\textcolor{magenta}{R#1}}{%
        \ifstrequal{#1}{4}{\textcolor{teal}{R#1}}{%
                           \textcolor{cyan}{R#1}%
        }}}}%
    }%
}}

\usepackage{multirow}
\usepackage{arydshln}
\usepackage{makecell}
\usepackage{enumitem}
\usepackage{mathtools}
\usepackage{algpseudocode}
\usepackage{kotex}
\usepackage{comment}

\usepackage{tikz}
\usepackage{adjustbox} 

\newcommand{\ours}{PhysTune}

\usepackage{blindtext}
\usepackage[most]{tcolorbox} 
\definecolor{block-gray}{gray}{0.95}

\newtcolorbox{zitat}[2][]{%
    colback=block-gray,
    boxrule=0pt,
    boxsep=0pt,
    top=2pt, bottom=2pt,
    before skip=2pt, after skip=2pt,
    breakable,
    enhanced jigsaw,
    borderline west={4pt}{0pt}{gray},
    title={#2\par},
    colbacktitle={block-gray},
    coltitle={black},
    fonttitle={\large\bfseries},
    attach title to upper={},
    #1,
}

\usepackage{algorithm}
\usepackage{cuted}
\usepackage{capt-of}  

\newcommand{\suppsec}[1]{Sec.~\textcolor{cvprblue}{S#1}}
\definecolor{cvprblue}{rgb}{0.21,0.49,0.74}
\usepackage[pagebackref,breaklinks,colorlinks,allcolors=cvprblue]{hyperref}

\def\confName{CVPR}
\def\confYear{2027}

\title{
PhysTune: Closed-Loop Physical Alignment of Autoregressive Motion Diffusion\\
}

\author{
Dohun Lim \qquad Sungchan Kim$^{*}$\\
Department of Computer Science and Artificial Intelligence, Jeonbuk National University\\
{\small\url{https://dohunn.github.io/PhysTune-page/}}
}

\begin{document}

%
\twocolumn[{%
\renewcommand\twocolumn[1][]{#1}%
\maketitle
\begin{center}
    \vspace{-1.5em}%
    \includegraphics[width=0.9\textwidth]{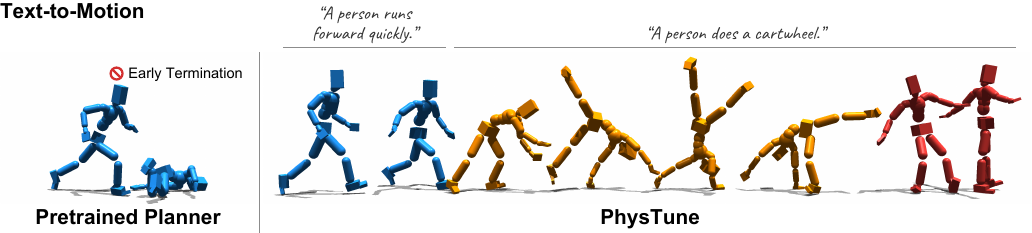}\\
    \includegraphics[width=0.9\textwidth]{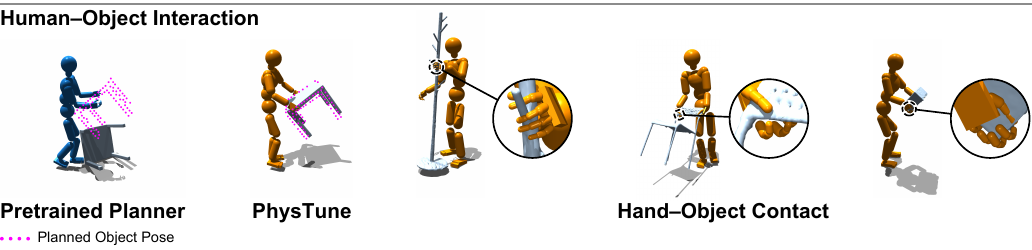}
    \vspace{-0.5em}%
    \captionof{figure}{\textbf{\ours{}} fine-tunes an autoregressive diffusion motion planner in a closed loop with PPO on an unbiased estimator of the diffusion likelihood ratio, improving physical alignment in long-term T2M and fine-grained HOI.
    (Top) unlike the pretrained planner, \ours{} lands successfully after a dynamic ``\emph{Cartwheel}''.
    (Bottom) \ours{} reduces the error between the generated and simulated object poses, enabling fine-grained contact with the object.}
    \label{fig:teaser_phystune}
\end{center}
}]

{\renewcommand{\thefootnote}{\fnsymbol{footnote}}%
 \footnotetext[1]{Corresponding author.}}
\begin{abstract}
Diffusion models generate expressive motion under diverse conditions and increasingly serve as planners for physics-based tracking controllers.
When a plan exceeds the controller's capabilities or violates environmental constraints, tracking errors can accumulate over long sequences and disrupt the precise contacts required for human--object interaction.
We introduce \ours{}, a reinforcement learning method that fine-tunes a pretrained autoregressive motion diffusion model using feedback from closed-loop execution in a physics simulator.
We treat each motion chunk passed to the controller as a single action and the intermediate denoising states as latent variables.
Using importance sampling over the latent denoising trajectory, we derive an unbiased estimator of the action likelihood ratio for chunk-level proximal policy optimization (PPO).
Moving PPO clipping from individual denoising steps to the motion chunk ties the policy update to the action whose execution the simulator evaluates.
We decompose the variance of the estimator into contributions from individual diffusion transitions and use this analysis to reduce variance by fixing the final denoising transition to that of the pretrained model.
On long-term text-driven motion generation and human--object interaction tasks, \ours{} improves physical alignment between planned and executed motion and achieves higher execution success rate than existing methods.
These gains hold across different motion planners and persist when \ours{} is combined with controller adaptation.
\end{abstract}    
\section{Introduction} \label{sec:intro}

Diffusion models have become a leading approach for synthesizing diverse and expressive motion in text-to-motion (T2M)~\cite{tevet2022human,zhang2023remodiffuse,zhang2024motiondiffuse,Zhang2024LargeMM} and human--object interaction (HOI) generation~\cite{li2023object,xu2023interdiff,zhang2025diffgrasp}.
Recent work uses these models as motion planners, with physics-based controllers executing their reference motions in simulation~\cite{lim2026bric,tevet2025closd,ren2023insactor}.
However, learning a kinematic motion distribution alone does not guarantee that generated plans are compatible with the character dynamics, the environment contact constraints, and the capabilities of a controller.
As a result, generated motions can exhibit nonphysical artifacts such as foot skating and ground penetration~\cite{yuan2023physdiff}, and even visually plausible plans may not be executed as intended~\cite{ren2023insactor}.
This plan--execution mismatch can accumulate across chunks~\cite{lim2026bric}, while small spatial or temporal errors can disrupt contact and object manipulation in fine-grained HOI~\cite{xu2025intermimic}.
We aim to achieve \emph{physical alignment} by reducing this mismatch so that the controller can execute motion plans as intended while preserving the planner’s ability to generate expressive motion.

Existing approaches improve execution through physics-based projection, closed-loop planning, or controller adaptation and inference-time guidance~\cite{yuan2023physdiff,tevet2025closd,lim2026bric}, without directly updating the generator from execution feedback.
Other approaches fine-tune the generator using a fixed predictor of tracking performance~\cite{serifi2024robot} or preferences and rewards derived from sequence-level execution outcomes~\cite{zhang2026physmodpo,yue2025rl}.
The former depends on predictive accuracy as the generated motion distribution changes, while the latter provides limited guidance for attributing execution failures to chunks and physical states.
These limitations motivate learning directly from chunk-level execution feedback in a closed loop.

For long-term motion generation and fine-grained HOI, we introduce \ours{}, which uses proximal policy optimization (PPO)~\cite{schulman2017proximal} to fine-tune an autoregressive diffusion planner for \emph{physical alignment}.
In our closed loop, the planner predicts the next motion chunk from previously executed motion and sends it as a single action to the environment formed by the tracking controller and physics simulator.
In this setup, if the character falls during the third of four chunks, the first two can receive positive advantages and the third a negative one.
Outcome-supervised GRPO~\cite{shao2024deepseekmath} normalizes rewards across samples for the same prompt, while PhysMoDPO~\cite{zhang2026physmodpo} ranks pairs of complete motions, so both provide sequence-level supervision.
Comparing candidate chunks at each decision would require a separate physics simulation from the same state for each candidate.
We use a frame-level critic to predict the expected return from each state and combine its predictions with execution rewards to estimate each chunk's advantage from a single rollout.

The marginal action likelihood of a diffusion planner is generally intractable.
PPO-style methods such as DDPO~\cite{black2024training} and DPPO~\cite{ren2025diffusion} therefore clip the likelihood ratio of each denoising transition separately, so the advantage of a motion chunk is not guaranteed to be applied to all of its transitions together. 
In contrast, \ours{} applies the execution outcome of each chunk, such as a clean execution or a failed object contact, to all of the transitions that generated it.
We obtain an unbiased estimate of the action likelihood ratio of a chunk by importance sampling over the latent denoising trajectory, and build a clipped surrogate objective on this estimate.
The advantage and the clipping decision of each chunk thus act on its entire generation trajectory, guiding the planner toward physical alignment.
Guided by a variance analysis, we keep the final denoising transition fixed to the pretrained model to reduce the estimator's variance.

We evaluate \ours~on long-term T2M using HumanML3D~\cite{guo2022generating} and on HOI using OMOMO~\cite{li2023object}.
With the critic, reward, and pretrained motion planner held fixed, \ours{} improves the success rate over DPPO~\cite{ren2025diffusion} by 32\%p on T2M and 8\%p on HOI.
We also show that fixing the final denoising transition improves task performance.
Combining \ours{} with methods that train or adapt the physics-based controller to the motion planner~\cite{tevet2025closd,lim2026bric} further improves performance, achieving state-of-the-art results on both tasks.
These results demonstrate that generator alignment is complementary to controller training and adaptation.

Our contributions are as follows.
\begin{itemize}
    \item \textbf{Closed-loop physical alignment.}
    We propose \ours{}, which fine-tunes an autoregressive diffusion planner conditioned on the previously executed motion through on-policy learning, using frame-level value estimation and chunk-level policy optimization.

    \item \textbf{Chunk-level optimization and variance reduction.}
    We derive an unbiased estimator of the chunk action likelihood ratio through importance sampling over latent trajectories and use it for joint clipping.
    We further introduce a variance-reduction design that fixes the final denoising transition to the pretrained model. 

    \item \textbf{Validation on long-term T2M and HOI.}
    We validate \ours{} on T2M with HumanML3D and on HOI with OMOMO, achieving state-of-the-art performance by complementing controller training and adaptation.
\end{itemize}
\section{Related Work} \label{sec:related_work}
\textbf{Physical Alignment of Kinematic Motion Models.}
Physics simulation and motion tracking~\cite{luo2023perpetual,peng2018deepmimic} reduce kinematic motion artifacts such as penetration.
PhysDiff~\cite{yuan2023physdiff} projects denoised samples into a physically plausible motion space using a simulator, without updating the generative model.
Other methods~\cite{lim2026bric,bao2026phygile,tevet2025closd,ren2023insactor} train or adapt a tracking controller to execute plans from a fixed kinematic model, yielding one-way alignment.
PARC~\cite{xu2025parc} iteratively retrains the generator on tracker-corrected motions, while InterMimic~\cite{xu2025intermimic} distills teacher actions and refined reference motions into a student control policy and further improves it with RL.
These methods do not directly optimize the motion planner with policy gradients from execution rewards.

RobotMDM~\cite{serifi2024robot} learns a critic that predicts tracking performance from a motion dataset, freezes it, and fine-tunes the planner to maximize the predicted value of generated motions, without using simulation during fine-tuning.
PhysMoDPO~\cite{zhang2026physmodpo} constructs preferred--dispreferred pairs from the physics-based execution of generated motions and applies Diffusion-DPO~\cite{wallace2024diffusion}.
RLPF~\cite{yue2025rl} applies critic-free GRPO~\cite{shao2024deepseekmath} to a token-based large motion model with tracking success and text alignment as the rewards.
In robotics, REFINE-DP~\cite{gu2026refine} jointly optimizes a diffusion planner that generates high-level commands and a low-level RL controller in simulation, applying per-denoising-transition DPPO~\cite{ren2025diffusion} updates to the planner.
We update an autoregressive diffusion planner for full-body motion using a chunk-level likelihood-ratio policy gradient and a frame-level critic within the same closed loop used at inference.

\textbf{RL for Diffusion/Flow Models and Policies.}
Reward-based fine-tuning of pretrained diffusion models formulates the denoising process as a Markov decision process (MDP).
The marginal likelihood of the final action requires integrating over intermediate latent variables, whereas the conditional likelihood of each Gaussian denoising transition can be computed directly.
DDPO~\cite{black2024training} and DPOK~\cite{fan2023dpok} treat each denoising transition as an action, with DDPO using transition-specific likelihood ratios for importance weighting and PPO clipping when reusing a batch.
ReinDiffuse~\cite{han2025reindiffuse} applies rule-based physical rewards to a motion diffusion model without a simulator.
DPPO~\cite{ren2025diffusion} combines the denoising MDP with the robot environment MDP to train diffusion policies with PPO, assigning the environment's advantage to the denoising transitions and using an additional denoising discount to place greater weight on later transitions.

GenPO~\cite{ding2026genpo} constructs an invertible generative process by doubling the action space and alternately updating the two components, and applies PPO with the likelihood of the augmented action.
For flow policies, FPO~\cite{mcallister2026flow} replaces the true likelihood ratio with a surrogate ratio built from differences in the conditional flow matching loss.
ReinFlow~\cite{zhang2026reinflow} injects learnable noise at each step with a separate noise network to construct a stochastic generation path, and applies PPO with its joint likelihood ratio.
\ours{} keeps the architecture and the sampling procedure of the pretrained planner, and treats intermediate samples as latent variables to construct an unbiased estimator of the marginal likelihood ratio of a motion chunk.
We use this estimator as a common importance weight and clipping criterion for the gradients of all denoising transitions.
\section{Method} \label{sec:method}

\begin{figure*}[t]
  \centering
  \begin{minipage}[t]{5.6cm}\vspace{0pt}\includegraphics{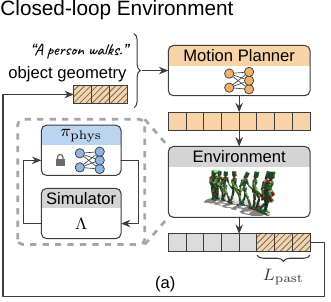}\end{minipage}\hfill
  \begin{minipage}[t]{11.3cm}\vspace{0pt}\includegraphics{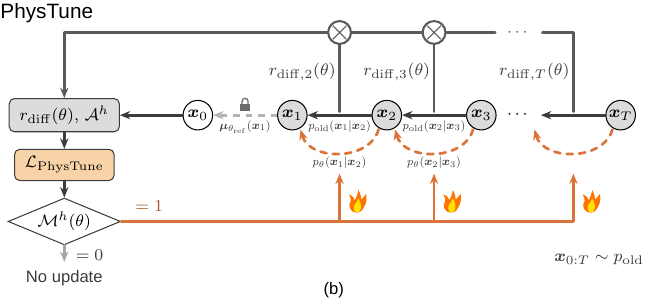}\end{minipage}\\[0.2cm]
  \includegraphics{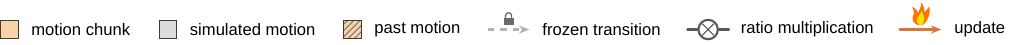}
  \caption{{\bf Method overview.}
  \textbf{(a) Closed-loop execution.}
  The autoregressive motion diffusion planner generates a motion chunk, which the controller tracks frame by frame in the simulator.
  The resulting motion conditions the next planning step.
  \textbf{(b) Planner optimization.}
  We treat each motion chunk as a single action in the objective $\mathcal{L}_{\text{\ours}}$~(\cref{eq:diff_ppo_objective}).
  For a denoising trajectory sampled from the rollout policy, we compute $r_{\text{diff}}(\theta)$ by multiplying the current-to-rollout likelihood ratio over all reverse transitions.
  When clipping is inactive for the sampled action, all denoising transition except the last contribute to the policy gradient.
  We omit the conditioning state $\boldsymbol{s}^h$ from the transition labels for clarity.
  }
  \label{fig:method_overview}
\end{figure*}
%
\subsection{Preliminaries} \label{subsec:preliminaries}

Throughout this section, motion refers to chunks of $L$ frames unless stated otherwise.
The subscript $t$ indexes diffusion steps, and the superscript $1{:}L$ indexes frames within a chunk.

\textbf{Autoregressive Motion Diffusion.}
Our motion planner is a signal-space diffusion model $G_\theta$ trained to generate motion chunks autoregressively with the following objective~\cite{tevet2025closd,xu2023interdiff,zhao2025dartcontrol}:
\begin{equation} \label{eq_diff_objective}
    \mathcal{L}_{\text{simple}} = \mathbb{E} \left[ \| \boldsymbol{x}_0^{1:L} - \hat{\boldsymbol{x}}_{0,\theta}^{1:L}(\boldsymbol{x}_t^{1:L}) \|_2^2 \right],
\end{equation}
%
where $\hat{\boldsymbol{x}}_{0,\theta}^{1:L}(\boldsymbol{x}_t^{1:L}) \coloneq G_{\theta}(\boldsymbol{x}_t^{1:L}, \boldsymbol{x}_{\text{past}},t,c)$ predicts the denoised motion chunk.
$\boldsymbol{x}_0^{1:L} \in \mathbb{R}^{L\times d}$ represents $L$ frames of human motion in a $d$-dimensional SMPL-based~\cite{loper2015smpl} representation, with object motion additionally included for HOI, and $\boldsymbol{x}_t^{1:L}$ is the noisy motion at diffusion step $t$.
$c$ is a condition such as a text prompt or an object point cloud, and $\boldsymbol{x}_{\text{past}} \in \mathbb{R}^{L_{\text{past}}\times d}$ contains the preceding $L_{\mathrm{past}}$ frames of motion as autoregressive context.
%
We model the reverse transition as an isotropic Gaussian
$p_\theta(\boldsymbol{x}_{t-1}^{1:L} | \boldsymbol{x}_{t}^{1:L}, c, \boldsymbol{x}_{\text{past}}) = \mathcal{N}(\boldsymbol{\mu}_{\theta}(\boldsymbol{x}_{t}^{1:L}, t, c, \boldsymbol{x}_{\text{past}}), \sigma_t^2 \mathrm{I})$ with
$\boldsymbol{\mu}_{\theta}(\boldsymbol{x}_{t}^{1:L}, t, c, \boldsymbol{x}_{\text{past}}) \coloneq \eta_t \hat{\boldsymbol{x}}_{0,\theta}^{1:L}(\boldsymbol{x}_t^{1:L}) + \sqrt{\alpha_t} (1 - \Bar{\alpha}_{t-1}) / (1 - \Bar{\alpha}_{t}) \boldsymbol{x}_t^{1:L}$,
where $\eta_t \coloneq \beta_t \sqrt{\Bar{\alpha}_{t-1}} / (1-\Bar{\alpha}_t)$, $\beta_t \coloneq 1 - \alpha_t$, $\Bar{\alpha}_t \coloneq \prod_{s=1}^t \alpha_s$, and $\Bar{\alpha}_0 \coloneq 1$~\cite{song2021denoising}.

\textbf{Proximal Policy Optimization (PPO).}
PPO~\cite{schulman2017proximal} is an on-policy reinforcement learning (RL) algorithm that uses gradient method to minimize the following clipped surrogate objective:
\begin{equation} \label{eq:ppo_clipped_objective}
    \mathcal{L}_{\text{PPO}} = -\mathbb{E}_{h} \left[ \min \left( r(\theta)\mathcal{A}^h, \text{clip}\left( r(\theta), 1-\epsilon, 1+\epsilon \right)\mathcal{A}^h \right) \right],
\end{equation}
where $r(\theta)=\pi_\theta (\boldsymbol{a}^h|\boldsymbol{s}^h) /\pi_{\theta_\text{old}} (\boldsymbol{a}^h|\boldsymbol{s}^h)$ is the likelihood ratio of the current policy to the rollout policy for the sampled action at state $\boldsymbol{s}^h$ and time $h$ (hereafter, the \emph{action ratio}).
$\theta_{\text{old}}$ denotes the parameters of the rollout policy and is abbreviated as \emph{old}.
$\mathcal{A}^h \in \mathbb{R}$ is the advantage estimate and $\epsilon$ determines the clipping range.
Clipping limits the incentive for large action-ratio change, moderating policy updates.

\subsection{Method Overview} \label{subsec:method_overview}

\cref{fig:method_overview} illustrates how \ours{} fine-tunes a motion planner through physics simulation.
$\pi_{\text{phys}}$ is a physics-based controller pretrained to imitate a motion dataset~\cite{mahmood2019amass,li2023object} in physics simulation~\cite{makoviychuk2021isaac}.
The motion planner $G_\theta$ acts as the RL policy and generates a motion chunk as its action.
The controller $\pi_{\text{phys}}$ tracks the chunk in the non-differentiable physics simulator $\Lambda$, yielding the executed motion $\boldsymbol{x}_{\text{exec}}^{1:L}$.
The planner therefore interacts with the composite environment $\Lambda \circ \pi_{\text{phys}}$~\cite{lim2026bric,tevet2025closd,ren2023insactor}.
To align the generated and the executed motions, we fine-tune $G_\theta$ with PPO toward the following objective:
\begin{equation} \label{eq:physical_alignment_problem}
    \min_\theta \mathbb{E}_h \left[ \| \boldsymbol{x}_{\text{exec}}^{1:L} - \boldsymbol{x}_{0}^{1:L}\|_2^2 \right],
\end{equation}
where $\boldsymbol{x}_{0}^{1:L}$ is the final sample from the planner's reverse diffusion process.
We treat each chunk spanning $L$ physics frames as a temporally extended action in a semi-MDP~\cite{sutton1999between}, as in action-chunking RL~\cite{li2026reinforcement}.

Exact evaluation of a diffusion policy's action likelihood generally requires marginalizing intermediate variables along its high-dimensional denoising trajectory, making the PPO action ratio  intractable.
\ours{} constructs an unbiased action-ratio estimator using importance sampling and uses it to optimize a PPO objective over motion chunks (\cref{subsec:diff_ppo_objective}).
We analyze the estimator's variance to identify a source of training instability (\cref{subsec:var_of_imp_samp}) and describe physics-loop fine-tuning in \cref{subsec:physics_loop}.

\subsection{Optimizing the Reverse Process via Importance Sampling} \label{subsec:diff_ppo_objective}

Prior denoising-as-MDP methods~\cite{black2024training,fan2023dpok,ren2025diffusion} avoid marginal likelihood evaluation by treating each reverse transition as an action.
DPPO~\cite{ren2025diffusion} combines this formula with the environment MDP to optimize each transition with PPO.
These methods~\cite{black2024training,ren2025diffusion} clip each transition ratio independently, so clipping can suppress different transitions within the same motion chunk.
\ours{} treats intermediate noisy states as latent variables and applies clipping to the likelihood ratio of the entire generation trajectory, defining a PPO objective over motion chunks.

Let $G_\theta$ induce the motion chunk distribution $p_\theta$.
We define the action as the generated motion chunk and the state as the condition $c$ paired with the most recently executed motion history:
\begin{align*}
    \boldsymbol{a}^{h:h+L-1} \coloneq \boldsymbol{x}_{0}^{1:L},\, \boldsymbol{s}^h \coloneq(c,\boldsymbol{x}_{\text{past}}).
\end{align*}
For brevity, we omit the frame superscript $1{:}L$ in the transition probabilities below.
Treating the intermediate noisy states as latent variables $\boldsymbol{z} \coloneq \boldsymbol{x}_{1:T}$, the marginal distribution of the action is
\begin{equation} \label{eq:diff_policy_marginalization}
    p_\theta(\boldsymbol{a}^{h:h+L-1}|\boldsymbol{s}^h) = \int p_{\theta} (\boldsymbol{a}^{h:h+L-1},\boldsymbol{z}|\boldsymbol{s}^h)\, d \boldsymbol{z},
\end{equation}
where $p_\theta(\boldsymbol{a}^{h:h+L-1},\boldsymbol{z}|\boldsymbol{s}^h) = p_\theta(\boldsymbol{x}_{0:T}|\boldsymbol{s}^h)$ is the joint distribution of the reverse process.
In this setting, the action ratio in \cref{eq:ppo_clipped_objective} is $r(\theta) = p_\theta(\boldsymbol{a}^{h:h+L-1}|\boldsymbol{s}^h)/p_{\text{old}}(\boldsymbol{a}^{h:h+L-1}|\boldsymbol{s}^h)$.

\textbf{Importance Sampling-based Action Ratio Estimation.}
Computing $r(\theta)$ directly requires evaluating the intractable integral in~\cref{eq:diff_policy_marginalization}.
During data collection, the rollout policy $p_{\text{old}}$ jointly samples $(\boldsymbol{x}_0,\boldsymbol{z})$.
We use these stored trajectories to estimate $r(\theta)$ by importance sampling (IS), with the posterior $p_{\text{old}}(\boldsymbol{z} | \boldsymbol{x}_0,\boldsymbol{s}^h)$ as the proposal distribution.
Applying IS and using the Markov factorization yields
\begin{equation} \label{eq:ppo_ratio_with_is_based_unbiased_estimator}
\begin{split}
    r(\theta) &= \int \frac{p_{\theta} (\boldsymbol{x}_{0:T}|\boldsymbol{s}^h)}{p_{\text{old}} (\boldsymbol{x}_{0:T} | \boldsymbol{s}^h)} \, p_{\text{old}} (\boldsymbol{z} | \boldsymbol{x}_{0}, \boldsymbol{s}^h) \, d\boldsymbol{z} \\
    &= \mathbb{E}_{p_{\text{old}}(\boldsymbol{z}|\boldsymbol{x}_0,\boldsymbol{s}^h)} \left[ r_{\text{diff}}(\theta) \right],
\end{split}
\end{equation}
where $r_{\text{diff}}(\theta) \coloneq \prod_{t=1}^{T} r_{\text{diff},t} (\theta)$ is the likelihood ratio of the full denoising trajectory.
The initial noise density cancels because both policies share the same initial noise distribution, leaving one likelihood ratio per reverse transition, $r_{\text{diff},t} (\theta) \coloneq p_{\theta}(\boldsymbol{x}_{t-1} | \boldsymbol{x}_{t},\boldsymbol{s}^h) / p_{\text{old}}(\boldsymbol{x}_{t-1} | \boldsymbol{x}_{t},\boldsymbol{s}^h)$.
By \cref{eq:ppo_ratio_with_is_based_unbiased_estimator}, $r_{\text{diff}}(\theta)$ is an unbiased estimator of the action ratio $r(\theta)$ conditioned on $\boldsymbol{x}_0$ and $\boldsymbol{s}^h$.
\ours{} applies PPO clipping to this estimator at the trajectory level, so all denoising transitions within a chunk share a single clipping decision and the same chunk advantage.

With the previous policy and the advantage $\mathcal{A}^h$ fixed, \cref{eq:ppo_ratio_with_is_based_unbiased_estimator} and the log-derivative trick give the gradient of the unclipped surrogate objective as
\begin{equation} \label{eq:diff_ppo_gradient_derivation}
\begin{split}
    &\nabla_\theta \mathbb{E}_{h} \left[ r(\theta) \mathcal{A}^h \right] = \\
    &\mathbb{E}_{h, p_{\text{old}}(\boldsymbol{z}|\boldsymbol{x}_0,\boldsymbol{s}^h), \boldsymbol{x}_0}\Big[ r_{\text{diff}}(\theta) \sum_{t=1}^T \nabla_{\theta} \log p_{\theta}(\boldsymbol{x}_{t-1}|\boldsymbol{x}_{t},\boldsymbol{s}^h)\, \mathcal{A}^h \Big].
\end{split}
\end{equation}
We implement the trajectory-level PPO-CLIP update for \ours{} by minimizing the following loss (see \suppsec{2} for the derivation):
%
\begin{equation} \label{eq:diff_ppo_objective}
\begin{split}
    \mathcal{L}_{\text{\ours}} = - \mathbb{E}_{h,\, \boldsymbol{x}_{0:T} \sim p_{\text{old}}} & \Big[ \text{sg} \left( \mathcal{M}^h(\theta)\, r_{\text{diff}}(\theta)\right) \mathcal{A}^h \\
    & \cdot \sum_{t=1}^T \log p_{\theta} \left( \boldsymbol{x}_{t-1} | \boldsymbol{x}_{t},\boldsymbol{s}^h \right) \Big],
\end{split}
\end{equation}
where $\mathcal{M}^h(\theta) \coloneq \mathbf{1} \{ r_{\text{diff}}(\theta)\mathcal{A}^h \leq \text{clip} (r_{\text{diff}}(\theta), 1-\epsilon, 1+\epsilon) \mathcal{A}^h\}$ sets a sample's gradient to zero when clipping makes the surrogate locally constant.
Here, $\mathbf{1}\{\cdot\}$ denotes the indicator function and $\operatorname{sg}$ denotes the stop-gradient operator.
During training, we add the regularization term from~\cite{fan2023dpok} to~\cref{eq:diff_ppo_objective}.
%

\subsection{Variance of Importance Sampling} \label{subsec:var_of_imp_samp}

High variance in the IS likelihood-ratio estimator of \cref{eq:ppo_ratio_with_is_based_unbiased_estimator} can destabilize policy updates.
We analyze how changes in denoised prediction contribute to this variance and use the analysis to limit variance growth during fine-tuning.

The conditional variance of $r_{\text{diff}}(\theta)$ given an action $\boldsymbol{x}_0$ is
\begin{equation} \label{eq:variance_of_is_ratio}
\begin{split}
    \mathrm{Var}(r_{\text{diff}}(\theta)\,|\,\boldsymbol{x}_0) = \mathbb{E}_{p_{\text{old}}(\boldsymbol{z}|\boldsymbol{x}_0,\boldsymbol{s}^h)} \big[ r_{\text{diff}}(\theta)^2 \big] - r(\theta)^2.
\end{split}
\end{equation}
Since \cref{eq:diff_ppo_objective} averages over complete trajectory $\boldsymbol{x}_{0:T}$, we average the conditional variance in
~\cref{eq:variance_of_is_ratio} over the action distribution $p_{\text{old}}(\boldsymbol{x}_0)$ to obtain
\begin{equation} \label{eq:upper_bound_variance_of_is_ratio}
\begin{split}
    \mathbb{E}_{\boldsymbol{x}_0} \left[ \mathrm{Var}(r_{\text{diff}}(\theta)\,|\,\boldsymbol{x}_0) \right] &= \mathbb{E}_{\boldsymbol{x}_{0:T}} \left[ r_{\text{diff}}(\theta)^2 \right] - \mathbb{E}_{\boldsymbol{x}_0} \left[ r(\theta)^2 \right] \\
    &= \mathrm{Var}(r_{\text{diff}} (\theta)) -  \mathrm{Var}(r (\theta))\\
    &\leq  \mathrm{Var}(r_{\text{diff}} (\theta)),
\end{split}
\end{equation}
%
where $\boldsymbol{x}_{0:T}, \boldsymbol{x}_{0} \sim p_{\text{old}}$. 
Since both likelihood ratios have mean one, the second equality of \cref{eq:upper_bound_variance_of_is_ratio} follows from $\mathrm{Var}(r_{\text{diff}}(\theta)) = \mathbb{E}_{\boldsymbol{x}_{0:T}}[r_{\text{diff}}(\theta)^2] - 1$ and $\mathrm{Var}(r(\theta)) = \mathbb{E}_{\boldsymbol{x}_0}[r(\theta)^2] - 1$.
The variance of the full-trajectory likelihood ratio, $\mathrm{Var}(r_{\text{diff}} (\theta))$, thus bounds the average conditional variance from above.
We decompose this bound into a sum of contributions from individual reverse transitions as follows.
\begin{equation} \label{eq:ratio_variance_decomp}
    \mathrm{Var}(r_{\text{diff}}(\theta)) = \sum_{t=1}^T \mathbb{E}_{\boldsymbol{x}_{0:T}} \left[ v_t (\boldsymbol{x}_t) \left( \prod_{s>t} r_{\text{diff},s}(\theta) \right)^2 \right],
\end{equation}
where $v_t (\boldsymbol{x}_t) \coloneq \exp{\left( w_t \| \delta \hat{\boldsymbol{x}}_{0}(\boldsymbol{x}_t) \|_2^2 \right)}-1$, $\delta \hat{\boldsymbol{x}}_{0}(\boldsymbol{x}_t) \coloneq \hat{\boldsymbol{x}}_{0, \theta}(\boldsymbol{x}_t)-\hat{\boldsymbol{x}}_{0, \text{old}}(\boldsymbol{x}_t)$, and $w_t \coloneq (\eta_t/\sigma_t)^2$.
$\sigma_t^2 = \beta_t(1-\bar{\alpha}_{t-1})/(1-\bar{\alpha}_t)$~\cite{ho2020denoising} is the variance of the DDPM~\cite{ho2020denoising} reverse transition.

In~\cref{eq:ratio_variance_decomp}, $v_t(\boldsymbol{x}_t)$ grows exponentially with the squared distance between the denoised motion predictions of the updated and rollout policies, with sensitivity set by $w_t$.
At transitions with large $w_t$, using the same fixed denoiser for both policies gives $v_t(\boldsymbol{x}_t) = 0$, while a small learning rate can limit variance growth by keeping their predictions close.
%
Under the default DDPM noise schedule~\cite{ho2020denoising}, the final transition at $t=1$ is deterministic ($\sigma_1^2 = 0$, $\bar{\alpha}_0 = 1$).
To support exploration and allow evaluation of the Gaussian transition likelihoods, DPPO~\cite{ren2025diffusion} sets a lower bound of 0.1 on the transition standard deviation $\sigma_t$.
With the same lower bound, $\sigma_1 = 0.1$ and $\eta_1 = 1$, so $w_1 = 100$.
Under our noise schedule, this value exceeds $w_t$ at every other transition, making the final transition's likelihood-ratio variance the most sensitive to given change in the denoised prediction.

By default, \ours{} uses the frozen pretrained reference model for the final denoising transition.
Because the updated and rollout policies share the model at $t=1$, their predictions coincide, giving $\delta\hat{\boldsymbol{x}}_0(\boldsymbol{x}_1) = 0$.
The shared transition therefore cancels in the trajectory likelihood ratio, and its variance contribution is $v_1(\boldsymbol{x}_1) = 0$.
The intermediate samples $\boldsymbol{x}_{1:T}$ form a latent trajectory initialized from the prior $p(\boldsymbol{x}_T)$.
The pretrained model then maps $\boldsymbol{x}_1$ to the action $\boldsymbol{x}_0$, playing a role analogous to the frozen decoder in a latent diffusion model~\cite{rombach2022high}.
We compare freezing and fine-tuning the final transition in~\cref{sec:experiments}.
We provide detailed derivations of \cref{eq:upper_bound_variance_of_is_ratio,eq:ratio_variance_decomp} in~ \suppsec{2}.

\subsection{Fine-Tuning in the Physics Loop} \label{subsec:physics_loop}
%
\begin{algorithm}[t!]
\caption{\ours}\label{alg:diff_ppo}
\hspace*{\algorithmicindent} \textbf{Input}: Pretrained motion planner $p_{\theta_{\text{ref}}}$ \\
\hspace*{\algorithmicindent} \quad \quad \quad Motion dataset $\mathcal{D}$ \\
\hspace*{\algorithmicindent} \quad \quad \quad Physics-based policy $\pi_{\text{phys}}$ \\
\hspace*{\algorithmicindent} \textbf{Output}: Finetuned motion planner $p_{\theta}$
\begin{algorithmic}[1]
    \State $p_\theta \leftarrow p_{\theta_{\text{ref}}}$; initialize $V_\phi$.
    \While {true}
        \State $\mathcal{B}_{\theta}=\{ \emptyset \}$, $\mathcal{B}_{V}=\{ \emptyset \}$
        \While{$h \le H$ \textbf{and not} terminated} 
        \State $\boldsymbol{s}^h = (c, \boldsymbol{x}_{\text{past}})$
        \State $\boldsymbol{x}_{0:T}^{1:L} \sim p_\theta(\cdot|\boldsymbol{s}^h); \boldsymbol{a}^{h:h+L-1} = \boldsymbol{x}_0^{1:L}$, $\boldsymbol{z} = \boldsymbol{x}_{1:T}^{1:L}$
        \State $\boldsymbol{x}_{\text{exec}}^{1:L} \leftarrow$ Execute $\boldsymbol{a}^{h:h+L-1};$ $\pi_{\text{phys}}$ was used.
        \State $\mathcal{R}^{h:h+L-1} \leftarrow$ Shaping reward
        \State $\boldsymbol{x}_{\text{past}} \leftarrow \boldsymbol{x}_{\text{exec}}^{L-L_{\text{past}}+1:L}$, $\boldsymbol{s}^{h+L} = (c, \boldsymbol{x}_{\text{past}})$
        \State Compute $\mathcal{A}^h$ by \cref{eq:chunk_advantage}
        \State $\mathcal{B}_{\theta} \leftarrow \mathcal{B}_{\theta} \cup \{(\boldsymbol{s}^h, \boldsymbol{a}^{h:h+L-1}, \boldsymbol{z}, \mathcal{A}^h)\}$
        \State $\mathcal{B}_{V} \leftarrow \mathcal{B}_{V} \cup \{(\boldsymbol{s}_{\text{ac}}^{h'}, \mathcal{R}^{h'}, \boldsymbol{s}_{\text{ac}}^{h'+1})\}_{h'=h}^{h+L-1}$
        \State $h \leftarrow h + L$
    \EndWhile
    \State Update $\theta$ on $\mathcal{B}_{\theta}$ by \cref{eq:diff_ppo_objective}; update $\phi$ on $\mathcal{B}_{V}$
    \EndWhile
\end{algorithmic}
\end{algorithm}
\cref{alg:diff_ppo} summarizes the training procedure for \ours; we describe the reward and critic designs below.

\textbf{Reward Shaping.}
The reward $\mathcal{R} = 0.5 (\mathcal{R}_{\text{PA}} + \mathcal{R}_{\text{IM}})$ combines a physical alignment reward $\mathcal{R}_{\text{PA}}$ with a reference-motion imitation reward $\mathcal{R}_{\text{IM}}$.
Considering \cref{eq:physical_alignment_problem}, we define $\mathcal{R}_{\text{PA}}$ as an exponential reward that increases as the error between $\boldsymbol{x}_{\text{exec}}^i$ and $\boldsymbol{x}_{0}^i$  decreases at each frame $i\in\{1,\dots,L\}$~\cite{luo2023perpetual}.
Maximizing $\mathcal{R}_{\text{PA}}$ alone can lead to reward hacking~\cite{amodei2016concrete}, where repetitive and easy-to-track motion receive high reward.
To discourage this behavior, we add $\mathcal{R}_{\text{IM}}$ to measure similarity between the executed motion $\boldsymbol{x}_{\text{exec}}^i$ and a dataset reference motion $\boldsymbol{x}_{\text{ref}}^{i}$ (see \suppsec{1} for details).

\textbf{Critic.}
Like PPO~\cite{schulman2017proximal} and DPPO~\cite{ren2025diffusion}, \ours{} uses an actor-critic architecture with a critic $V_{\phi}$ parameterized by $\phi$ to approximate the state-value function $V^{\pi_\theta}$ of policy $\pi_\theta$.
We compute the chunk advantage from discounted rewards over executed frames and the critic's state-value estimates.
The planner's input state $\boldsymbol{s}^h$ omits physical quantities such as contact forces.
Our asymmetric critic~\cite{Pinto-RSS-18} therefore takes both $\boldsymbol{s}^h$ and the tracking policy's physical state $\boldsymbol{s}_{\text{phys}}^h$ as input.
The resulting chunk advantage $\mathcal{A}^h$ is
\begin{equation} \label{eq:chunk_advantage}
    \mathcal{A}^h = \sum_{i=1}^{L} \gamma(i-1) \mathcal{R}^{h+i-1} + \gamma(L) V_\phi(\boldsymbol{s}_{\text{ac}}^{h+L}) - V_\phi(\boldsymbol{s}_{\text{ac}}^h),
\end{equation}
where $\boldsymbol{s}_{\text{ac}}^h \coloneq (\boldsymbol{s}^h, \boldsymbol{s}_{\text{phys}}^h)$. 
$\mathcal{R}^{h+i-1}$ is the reward at physics frame $(h+i-1)$, and $\gamma(i)$ is the cumulative discount factor over the first $i$ frames of the chunk.
\cref{alg:diff_ppo} summarizes the training procedure for \ours.
\section{Experiments} \label{sec:experiments}

\subsection{Setup} \label{subsec:exp_setup}

\textbf{Tasks and Datasets.}
For T2M, we use HumanML3D~\cite{guo2022generating} to generate long-term motion sequences for 32 combinations of text instructions~\cite{barquero2024seamless}.
For HOI, we evaluate on distilled OMOMO~\cite{xu2025intermimic}, which uses subject-specific teacher policies to refine motions from the 17 subjects and 13 objects in OMOMO.
We reserve subject 14 for testing and use the remaining subjects for training.

\textbf{Models.}
We use DiP~\cite{tevet2025closd} as the diffusion motion planner for both tasks and also evaluate InterDiff~\cite{xu2023interdiff} on HOI.
Both planners are autoregressive Transformers~\cite{vaswani2017attention} with 10 diffusion timesteps, conditioned on the past motion and a text instruction.
DiP generates $L=40$ frames per motion chunk given $L_{\mathrm{past}}=20$ past frames, while InterDiff generates $L=25$ frames given $L_{\mathrm{past}}=10$ past frames.
For HOI, we also condition the planner on object geometry using either a basis point set~(BPS)~\cite{prokudin2019efficient} or a point cloud~\cite{qi2017pointnet}.
DiP is used for both tasks and InterDiff for HOI.
PHC~\cite{luo2023perpetual} and InterMimic~\cite{xu2025intermimic} are physics-based tracking policies pretrained by imitation learning on AMASS~\cite{mahmood2019amass} and OMOMO, respectively.
We use PHC as the T2M controller.
For HOI, we distill a student controller from the frozen InterMimic policy so that the student requires only the next frame's target state as its motion reference (see \suppsec{1} for further details).
%

\textbf{Comparison with Existing Methods.}
The \emph{baseline} pairs a pretrained planner (DiP or InterDiff) with a physics-based controller (PHC or InterMimic) without fine-tuning.
We compare \ours{} with BRIC~\cite{lim2026bric} and CLoSD~\cite{tevet2025closd}, which fine-tune the controller with the planner fixed ($\text{P}\leftarrow\text{C}$), and with RobotMDM and DPPO, which fine-tune the planner with the controller fixed ($\text{P}\rightarrow\text{C}$).
DPPO~\cite{ren2025diffusion} provides a direct comparison because it also uses PPO to fine-tune a diffusion policy.
For bidirectional alignment ($\text{P}\leftrightarrow\text{C}$), we combine the planner fine-tuned by \ours{} with BRIC or CLoSD.
For each task and dataset, we compare fine-tuning methods starting from the same pretrained planner and controller.

\textbf{Metrics.}
For both tasks, the \emph{success rate} is computed as the fraction of sequences for which closed-loop execution across autoregressive steps reaches or exceeds the input sequence length, averaged over all motions.
For T2M, we terminate an episode when the humanoid's global root height falls to or below 0.15m~\cite{tevet2025closd} and define the \emph{execution rate} as the ratio of executed motion length to the ground-truth motion length~\cite{lim2026bric}.
We evaluate motion expressiveness using R-Precision (R-Prec), Multimodal Distance (MM-Dist), Diversity~(Div), and Fr\'echet Inception Distance (FID)~\cite{guo2022generating}.
We measure transition smoothness using Peak Jerk (PJ) and Area Under the Jerk Curve (AUJ)~\cite{barquero2024seamless}.
To assess physical plausibility, we accumulate per-frame values of \emph{penetration}~(Pen), \emph{floating}~(Float), and \emph{foot skating}~(Skate) over each generated motion~\cite{yuan2023physdiff}.
We also report metrics weighted by execution rate to account for early termination~\cite{lim2026bric}.

For HOI, we evaluate the \emph{success rate (PA)} using a termination condition based on the physical alignment error defined in \cref{eq:physical_alignment_problem}.
We also report a contact-based success rate~(\emph{success rate (INT)}), which additionally requires the simulated hands to reproduce the ground-truth hand–object contacts.
We measure the tracking error between planned and executed motions using the \emph{mean per joint position error}~(MPJPE) for the human and the object pose tracking error $E_{o}$ for the object.
We average all metrics over 10 trials per motion sequence.

\subsection{Performance Evaluations} \label{subsec:exp_performance}
\begin{table*}[t]
    \centering
    
    \resizebox{1.0\textwidth}{!}{%
        \begin{tabular}{c l c cccc cccc ccc} \hline \toprule
            & & \multirow{2}{*}{Succ. / Exec.} & \multicolumn{4}{c}{Subsequences} & \multicolumn{4}{c}{Transition} & \multicolumn{3}{c}{Physics-based metrics} \\
            
            \cmidrule(lr){4-7} \cmidrule(lr){8-11} \cmidrule(lr){12-14} 
            
            & & & R-prec~$\uparrow$ & FID~$\downarrow$ & Div~$\rightarrow$ & MM-Dist~$\downarrow$ & FID~$\downarrow$ & Div~$\rightarrow$ & PJ~$\rightarrow$ & AUJ~$\downarrow$ & Float~$\downarrow$ & Skate~$\downarrow$ & Pen~$\downarrow$
            \\ \hline
            
            & GT & - & 0.796 & 0.00 & 9.34 & 2.97 & 0.00 & 9.54 & 0.04 & 0.07 & $22.57$ & $4.54$ & $0.000$
            \\ \hline \hline
            
            \multirow[c]{2}{*}{%
                \rotatebox[origin=c]{90}{%
                    \scalebox{0.7}{Planner}%
                }%
            } & FlowMDM~\cite{barquero2024seamless} & - & 0.685 & 0.29 & 9.58 & 3.61 & 1.38 & 8.79 & 0.06 & 0.51 & $21.40$ & $6.64$ & $0.04$ 
            \\
            
            & DiP~\cite{tevet2025closd} & - & 0.456 & 2.30 & 7.78 & 5.07 & 3.27 & 7.81 & 0.70 & 1.80 & $11.02$ & $7.24$ & $0.07$ 
            \\
            
            \hline \hline

            \rotatebox[origin=c]{90}{%
                \scalebox{0.8}{-}%
            } & Baseline~\cite{tevet2025closd,luo2023perpetual} & $0.113$ / $0.367$ & $0.234$ & $21.63$ & $5.02$ & $7.40$ & $25.23$ & $5.08$ & $0.09$~($0.25$) & $1.07$~($5.85$) & $22.75$~($610.23$) & $2.02$~($49.60$) & $0.03$~($0.11$)
            \\
            \hline
            


            \multirow[c]{5}{*}{%
                \rotatebox[origin=c]{90}{%
                    \scalebox{0.8}{$\text{P}\rightarrow\text{C}$}%
                }%
            } & RobotMDM~\cite{serifi2024robot} & $0.276$ / $0.565$ & $0.332$ & $13.31$ & $6.21$ & $6.59$ & $15.73$ & $6.43$ & $0.09$~($0.16$) & $2.16$~($5.28$) & $22.89$~($129.87$) & $3.30$~($12.38$) & $0.0003$~($0.0014$) 
            \\

            & DPPO~\cite{ren2025diffusion} & $0.364$ / $0.660$ & $0.367$ & $9.08$ & $6.84$ & $6.22$ & $10.45$ & $6.96$ & $0.08$~($0.13$) & $1.74$~($3.59$) & $20.98$~($115.95$) & $2.90$~($10.39$) & $0.0007$~($0.008$) 
            \\

            & DPPO$^{\dagger}$~\cite{ren2025diffusion} & $0.307$ / $0.608$ & $0.338$ & $10.56$ & $6.56$ & $6.42$ & $11.82$ & $6.76$ & $0.07$~($0.12$) & $1.32$~($3.24$) & $20.23$~($101.20$) & $2.17$~($7.44$) & $0.0005$~($0.014$) 
            \\
            
            & \ours~($\boldsymbol{x}_{0,\theta}$)
            & $0.639$ / $0.840$ & $0.393$ & $9.31$ & $6.84$ & $5.95$ & $11.53$ & $6.79$ & $\bf0.05$~($0.06$) & $\bf0.25$~($0.64$) & $\bf16.90$~($34.50$) & $\bf1.61$~($2.69$) & $\bf0.0001$~($0.0004$) \\
            
            & \ours & $\bf0.684$ / $\bf0.856$ & $\bf0.422$ & $\bf6.70$ & $\bf7.07$ & $\bf5.63$ & $\bf7.98$ & $\bf6.99$ & $0.06$~($0.07$) & $0.63$~($1.06$) & $17.89$~($36.06$) & $1.80$~($2.96$) & $0.001$~($0.003$) \\
            
            \hline \hline

            \multirow[c]{2}{*}{%
                \rotatebox[origin=c]{90}{%
                    \scalebox{0.8}{$\text{P}\leftarrow\text{C}$}%
                }%
            } & CLoSD~\cite{tevet2025closd} & $0.322$ / $0.575$ & $0.277$ & $13.03$ & $6.50$ & $6.87$ & $15.53$ & $6.43$ & $0.07$~($0.12$) & $0.42$~($2.08$) & $22.92$~($383.13$) & $3.13$~($36.51$) & $0.03$~($0.09$) 
            \\

            & BRIC~\cite{lim2026bric} & $0.494$ / $0.703$ & $0.326$ & $7.96$ & $7.16$ & $6.45$ & $8.90$ & $\bf7.35$ & $0.07$~($0.11$) & $0.45$~($1.52$) & $18.13$~($243.61$) & $3.42$~($32.98$) & $0.04$~($0.17$)
            \\
            \hline
            
            \multirow[c]{2}{*}{%
                \rotatebox[origin=c]{90}{%
                    \scalebox{0.8}{$\text{P}\leftrightarrow\text{C}$}%
                }%
            }& \ours + CLoSD~\cite{tevet2025closd} & $\bf0.851$ / $0.935$ & $0.426$ & $8.23$ & $6.79$ & $5.59$ & $10.87$ & $6.22$ & $\bf0.05$~($0.05$) & $\bf0.30$~($0.45$) & $16.76$~($22.78$) & $3.72$~($4.95$) & $0.0004$~($0.001$) \\

            & \ours + BRIC~\cite{lim2026bric} & $0.839$ / $\bf0.940$ & $\bf0.458$ & $\bf6.20$ & $\bf7.18$ & $\bf5.34$ & $\bf7.49$ & $7.22$ & $\bf0.05$~($0.05$) & $0.49$~($0.64$) & $\bf15.33$~($18.34$) & $\bf2.98$~($3.42$) & $\bf0.0002$~($0.0006$) \\
            
            \bottomrule \hline
        \end{tabular}
    }
    \caption{
        \textbf{Comparisons on T2M using the long-term HumanML3D dataset~\cite{barquero2024seamless,guo2022generating}.} 
        In the first column, ``$\text{P}\rightarrow\text{C}$'' denotes fine-tuning the motion planner using feedback from physics simulation, and ``$\text{P}\leftarrow\text{C}$'' denotes fine-tuning the physics-based controller to track the generated plans.
        ``$\text{P}\leftrightarrow\text{C}$'' combines both alignment directions, and ``Planner'' denotes evaluation of the kinematic motion planner without simulation.
        The DPPO variant marked with ``$\dagger$'' uses the same frame-level critic as \ours{}. 
        The variant of \ours{} labeled ($\boldsymbol{x}_{0,\theta}$) fine-tunes the final denoising transition, which is frozen in the default setting.
        For the physical plausibility, PJ and AUJ, values in parentheses are weighted by the execution rate to account for early termination.
    }
    \label{tab:main_res_longterm_t2m}
\end{table*}
\begin{table*}[t]
    \centering
    \resizebox{1.0\linewidth}{!}{
        \begin{tabular}{c l cccccc cccccc} \hline \toprule
            & & \multicolumn{6}{c}{OMOMO~\cite{li2023object}-Train} & \multicolumn{6}{c}{OMOMO~\cite{li2023object}-Test}
            
            \\

            \cmidrule(lr){3-8} \cmidrule(lr){9-14}

            

            & & $\text{Succ.}~({\text{INT}})$~$\uparrow$ & $\text{Succ.}~({\text{PA}})$~$\uparrow$ & MPJPE$~\downarrow$ & $E_o~\downarrow$ & $\text{AUJ}_{H}$~$\downarrow$ & $\text{AUJ}_{O}$~$\downarrow$
            
            & $\text{Succ.}~({\text{INT}})$~$\uparrow$ & $\text{Succ.}~({\text{PA}})$~$\uparrow$ & MPJPE$~\downarrow$ & $E_o~\downarrow$ & $\text{AUJ}_{H}$~$\downarrow$ & $\text{AUJ}_{O}$~$\downarrow$

            
            \\
            
            

            
            \hline

            \rotatebox[origin=c]{90}{-} & GT 
            & $0.849$ & $0.858$ & $0.055$ & $0.099$ & $15.55$ & $3.33$
            
            & $0.799$ & $0.802$ & $0.059$ & $0.114$ & $9.75$ & $2.82$
            
            
            \\
            \hline \hline

            \multirow[c]{2}{*}{\rotatebox[origin=c]{90}{-}} & Baseline~\cite{tevet2025closd,xu2025intermimic} 
            & $0.758$ & $0.793$ & $0.056$ & $0.116$ & $19.69$ & $4.46$

            & $0.546$ & $0.630$ & $0.065$ & $0.151$ & $15.91$ & $3.21$

            
            \\

            & Baseline$^{\#}$~\cite{xu2023interdiff,xu2025intermimic}
            & $0.436$ & $0.593$ & $0.059$ & $0.163$ & $17.48$ & $3.36$

            & $0.243$ & $0.526$ & $0.058$ & $0.183$ & $12.26$ & $2.41$

            
            \\
            \hline

            
            

            
            
            

            
            
            \multirow[c]{6}{*}{%
                \rotatebox[origin=c]{90}{%
                    \scalebox{0.8}{$\text{P}\rightarrow\text{C}$}%
                }%
            } & RobotMDM~\cite{serifi2024robot} 
            & $0.754$ & $0.790$ & $0.056$ & $0.116$ & $20.01$ & $4.60$ 

            & $0.552$ & $0.630$ & $0.065$ & $0.154$ & $14.51$ & $3.09$

            
            \\
            
            & DPPO~\cite{ren2025diffusion} 
            & $0.760$ & $0.788$ & $0.056$ & $0.116$ & $20.00$ & $4.52$

            & $0.563$ & $0.643$ & $0.065$ & $0.155$ & $15.19$ & $3.13$

            
            \\

            & DPPO$^\dagger$~\cite{ren2025diffusion} 
            & $0.762$ & $0.799$ & $0.054$ & $0.114$ & $19.12$ & $4.52$

            & $0.562$ & $0.665$ & $0.061$ & $0.149$ & $12.50$ & $2.70$ 

            
            \\
            
            
            

            
            
            & \ours~($\boldsymbol{x}_{0,\theta}$)
            & $0.779$ & $0.822$ & $0.055$ & $0.113$ & $18.28$ & $4.25$

            & $0.613$ & $0.704$ & $0.061$ & $0.145$ & $13.07$ & $2.91$
            
            
            \\
            
            & \ours
            & $\bf0.781$ & $\bf0.824$ & $0.054$ & $\bf0.112$ & $18.93$ & $4.24$

            & $\bf0.626$ & $\bf0.722$ & $0.059$ & $\bf0.141$ & $14.21$ & $3.26$
            
            
            \\
            
            & \ours$^{\#}$
            & $0.523$ & $0.721$ & $\bf0.053$ & $0.142$ & $\bf16.21$ & $\bf3.23$

            & $0.292$ & $0.674$ & $\bf0.048$ & $0.156$ & $\bf9.64$ & $\bf1.95$

            
            \\
            \hline \hline

            \multirow[c]{2}{*}{%
                \rotatebox[origin=c]{90}{%
                    \scalebox{0.8}{$\text{P}\leftarrow\text{C}$}%
                }%
            } & CLoSD~\cite{tevet2025closd} 
            & $0.788$ & $0.847$ & $0.060$ & $0.114$ & $17.40$ & $3.88$ 
            
            & $0.615$ & $0.727$ & $0.068$ & $0.150$ & $14.04$ & $3.21$ 

            
            \\
            
            & BRIC~\cite{lim2026bric} 
            & $0.794$ & $0.840$ & $0.058$ & $0.112$ & $\bf16.72$ & $4.20$ 
            
            & $0.631$ & $0.736$ & $0.068$ & $0.145$ & $12.40$ & $3.02$

            
            \\
            \hline
            
            \multirow[c]{2}{*}{%
                \rotatebox[origin=c]{90}{%
                    \scalebox{0.8}{$\text{P}\leftrightarrow\text{C}$}%
                }%
            } & \ours + CLoSD~\cite{tevet2025closd} 
            & $0.793$ & $0.868$ & $0.058$ & $0.111$ & $17.44$ & $\bf3.70$
            
            & $\bf0.690$ & $0.797$ & $\bf0.061$ & $\bf0.136$ & $12.06$ & $2.64$
            
            \\
            
            & \ours + BRIC~\cite{lim2026bric} 
            & $\bf0.803$ & $\bf0.871$ & $\bf0.057$ & $\bf0.109$ & $17.46$ & $3.89$
            
            & $0.680$ & $\bf0.804$ & $\bf0.061$ & $0.138$ & $\bf11.92$ & $\bf2.55$

            \\
            
            \bottomrule \hline
        \end{tabular}
    }
    \caption{
        \textbf{Human--object interaction on OMOMO~\cite{li2023object} dataset.} Entries marked with ``\#'' use InterDiff~\cite{xu2023interdiff} as the motion planner. 
        We compute all metrics, including those reported for \emph{GT}, on motions executed in physically simulation. $\text{AUJ}_\text{H}$ and $\text{AUJ}_\text{O}$ denote the areas under the jerk curve for the human and the object, respectively.
    }\label{tab:main_res_human_object_interaction}
\end{table*}

\textbf{Text-to-Motion.}
In \cref{tab:main_res_longterm_t2m}, \ours{} achieves a success rate of 0.684 and an R-Prec of 0.422, outperforming both planner fine-tuning methods (RobotMDM~\cite{serifi2024robot} and DPPO~\cite{ren2025diffusion}) and methods that fine-tune the tracking controller~\cite{luo2023perpetual} (BRIC~\cite{lim2026bric} and CLoSD~\cite{tevet2025closd}) on both metrics.
The gains in success rate and R-Prec suggest that more motions can be executed to completion while remaining faithful to the next instructions.
The gains extend to PJ, AUJ, and Float, with a similar trend for execution-rate-weighted metrics.
Among methods that fine-tune the planner, \ours{} achieves the lowest PJ (0.05) and AUJ (0.25), indicating smoother transitions between different instructions.

\textbf{Human--Object Interaction.}
As shown in \cref{tab:main_res_human_object_interaction}, \ours{} achieves the highest motion success rate under the tracking-error termination criterion and the highest framewise contact accuracy, \textit{Succ.~(INT)}.
With plans generated by \ours{}, the controller completes more sequences and more accurately reproduces the annotated human--object contacts.
Fine-tuning improves the performance over the corresponding \emph{baseline} for both DiP~\cite{tevet2025closd} and InterDiff~\cite{xu2023interdiff}.
The smaller gains on HOI than on T2M may partly reflect differences in the training data.
The OMOMO~\cite{li2023object} motions used for HOI have already been refined in physics simulation~\cite{xu2025intermimic} and therefore contain fewer physical artifacts for fine-tuning to correct than the motion capture sequences in HumanML3D~\cite{guo2022generating}.
%
%

\textbf{Ablation Study.}
DPPO~\cite{ren2025diffusion} treats a motion chunk as one environment step and estimates one value per chunk, whereas \ours{} estimates a value per frame to match the per-frame rewards~(\cref{subsec:physics_loop}).
We construct DPPO$^{\dagger}$ by replacing DPPO's chunk-level critic with the frame-level critic used in~\ours{} while retaining the original DPPO objective.
This change alone yields lower performance on T2M and slightly better performance on HOI~(\cref{tab:main_res_longterm_t2m,tab:main_res_human_object_interaction}). 
With both methods using the same frame-level critic design, \ours{} achieves a success rate of 38\%p higher than $\text{DPPO}^{\dagger}$ on T2M and 6\%p higher on HOI.
We examine the effect of freezing the final denoising transition in~\cref{subsec:discussion_var}.

\textbf{Bidirectional Physical Alignment.}
We pair the planner fine-tuned by \ours{} with BRIC~\cite{lim2026bric} and CLoSD~\cite{tevet2025closd}, both of which adapt the tracking controller to the generated plans.
Adding \ours{} to controller fine-tuning raises the T2M R-Prec of BRIC by 0.132 and the HOI Succ.~(INT) of CLoSD by 7.5 points (last two rows of \cref{tab:main_res_longterm_t2m,tab:main_res_human_object_interaction}).
On T2M, bidirectional alignment also achieves a higher R-Prec than the kinematic planner DiP~\cite{tevet2025closd} alone.
Even a fine-tuned controller can deviate from the intended motion when a plan is physically infeasible.
By reducing these artifacts in the plan, \ours{} may help the controller reproduce the actions specified by the text more faithfully.

\begin{figure}[t]
\captionsetup[subfigure]{justification=centering}
    \centering
    \begin{subfigure}[t]{1.0\linewidth}
        \centering
        \includegraphics[width=1\textwidth]{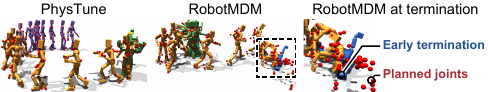}
        \caption{}
    \end{subfigure}\vfil%
    \begin{subfigure}[t]{1.0\linewidth}
        \centering
        \includegraphics[width=1\textwidth]{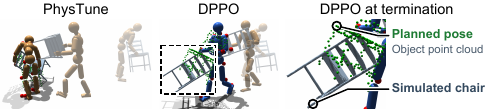}
        \caption{}
    \end{subfigure}\vfil
    \caption{
    {\bf Qualitative results on (a) T2M and (b) HOI.}
    Red markers show the generated motion, and the blue humanoid marks the termination frame.
    In (a), motion progresses from green to purple.
    In (b), opacity increases over time, and the green point cloud shows the generated object pose.
    The right-hand insets highlight where each baseline fails.
    }
    \label{fig:qual_res}
\end{figure}

\textbf{Qualitative Results.}
In~\cref{fig:qual_res}(a), the three colors distinguish the motion segments corresponding to successive T2M instructions.
RobotMDM falls during a transition, while \ours{} completes both transitions without falling.
In~\cref{fig:qual_res}(b), DPPO drops the chair while carrying it, whereas \ours{} lifts the chair, maintaining contact while carrying it, and sets it down.
In the T2M example at the top of~\cref{fig:teaser_phystune}, \ours{} + BRIC lands the ``\emph{Cartwheel}'', while the pretrained model falls.
In the HOI examples at the bottom, \ours{} maintains hand--object contact where the pretrained model loses it.

\subsection{Discussion about the Variance} \label{subsec:discussion_var}

\begin{table}[t]
    \centering
    \resizebox{1.0\linewidth}{!}{
        \begin{tabular}{clc@{\hspace{1.5em}}clc}
            \toprule
            Task & Last step & $\mathrm{Var}(r_{\text{diff}}(\theta))$~$\downarrow$ &
            Task & Last step & $\mathrm{Var}(r_{\text{diff}}(\theta))$~$\downarrow$
            \\
            \midrule

            \multirow{2}{*}{T2M} & $\boldsymbol{x}_{0,\theta}$ & $0.056$ &
            \multirow{2}{*}{HOI} & $\boldsymbol{x}_{0,\theta}$ & $8.7 \times 10^{-3}$
            \\

            & $\boldsymbol{x}_{0,\theta_{\text{ref}}}$~(\ours{}) & $\bf0.014$ &
            & $\boldsymbol{x}_{0,\theta_{\text{ref}}}$~(\ours{}) & $\bf2.0 \times 10^{-3}$
            \\

            \bottomrule
        \end{tabular}
    }
    \caption{
        \textbf{Variance of the latent-variable likelihood ratio.} Using DiP~\cite{tevet2025closd} as the motion planner, we compare freezing the pretrained final denoising transition ($\boldsymbol{x}_{0,\theta_{\text{ref}}}$) with fine-tuning it ($\boldsymbol{x}_{0,\theta}$).
    }
    \label{tab:var_rdiff}
\end{table}
\begin{figure}[t]
    \centering
    \includegraphics[width=1.0\linewidth]{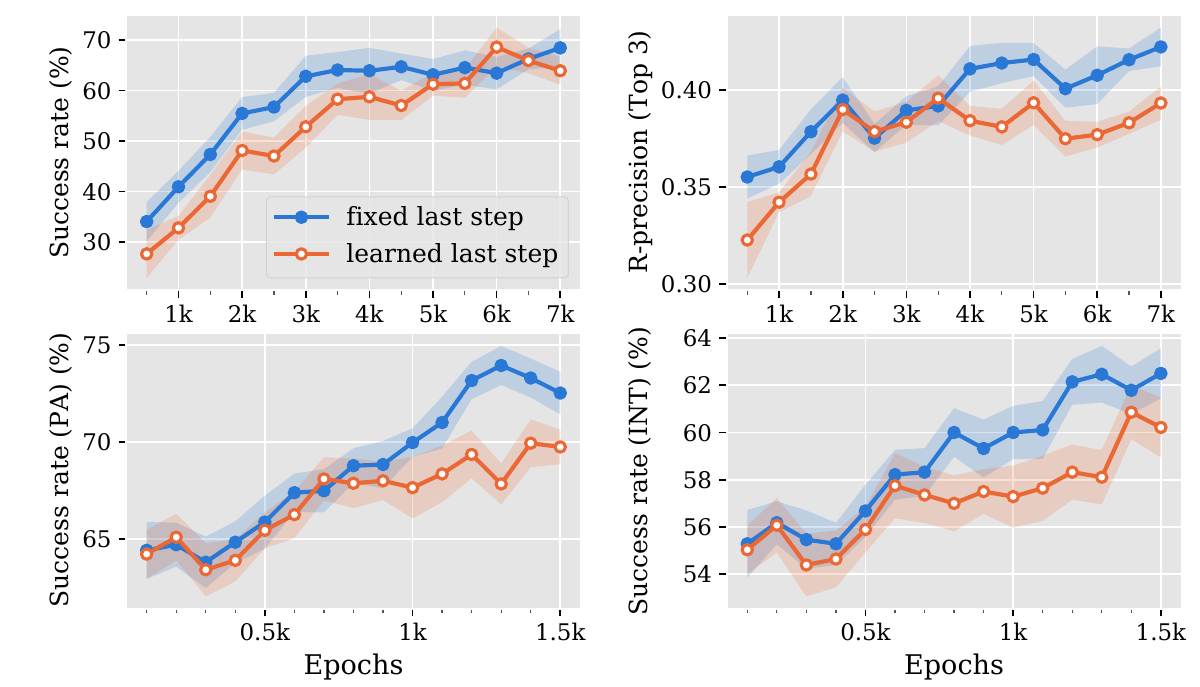}
    \caption{
        {\bf Effect of freezing the final denoising transition.}
        The top row shows T2M success rate and R-precision.
        The bottom shows HOI success rates~(\emph{PA}, \emph{INT}) on HOI. Blue and orange curves correspond to freezing and fine-tuning the final transition, respectively.
        Shaded regions indicate $95\%$ confidence intervals.
    }
    \label{fig:eff_fixed_laststep}
\end{figure}

\textbf{Latent-Variable Ratio.}
We test the variance analysis in~\cref{subsec:var_of_imp_samp} by comparing two settings of the final denoising transition at $t=1$.
In \cref{tab:var_rdiff}, ``$\boldsymbol{x}_{0,\theta_{\text{ref}}}$'' denotes the setting in which we freeze the pretrained transition, and ``$\boldsymbol{x}_{0,\theta}$'' in which we train it with a positive noise standard deviation $\sigma_1 > 0$, as in DPPO.
On both T2M and HOI, freezing the transition reduces the variance of $r_{\text{diff}}(\theta)$, consistent with our analysis.
The lower variance coincides with faster improvement during training and higher final performance on both tasks~(\cref{fig:eff_fixed_laststep}).

\textbf{Effect on Physical Plausibility.}
Training the final transition yields better scores on some physical plausibility metrics.
We hypothesize that the frozen transition, learned solely from motion data, shifts the output towards the training distribution and partially offsets the physical corrections made in early denoising steps.

\subsection{Limitation}

Although \ours{} improves over the baseline on HOI, the gains are smaller than on T2M.
Physics-based refinement of the HOI training data may leave fewer artifacts for fine-tuning to correct.
We also hypothesize that HOI fine-tuning is more difficult because the planner must balance rewards for tracking human motion, tracking object pose, and matching human--object contact.
Future work could investigate whether adapting these reward weights during fine-tuning improves contact accuracy while preserving human and object tracking accuracy.
%
%
\section{Conclusion} \label{sec:conclusion}

We present \ours{}, a method that fine-tunes an autoregressive motion diffusion planner using feedback from closed-loop execution in a physics simulator.
We treat each motion chunk as a single action and use importance sampling over the latent diffusion path to estimate the action-level likelihood ratio for PPO.
Our analysis of how individual denoising transitions contribute to the variance of this estimator motivates fixing the final transition to that of the pretrained model.
Experiments on T2M and HOI show that \ours{} narrows the gap between planned and executed motion and improves execution success rates across different motion planners.
Combining \ours{} with existing controller adaptation methods yields further gains, indicating that training the planner to produce executable motions complements training the controller to track them.
%
{
    \small
    \bibliographystyle{ieeenat_fullname}
    \bibliography{main}

@String(TOG= {ACM Trans. Graph.})

@String(AAAI = {AAAI})

@String(TOG   = {ACM TOG})

@article{fan2023dpok,
  title={Dpok: Reinforcement learning for fine-tuning text-to-image diffusion models},
  author={Fan, Ying and Watkins, Olivia and Du, Yuqing and Liu, Hao and Ryu, Moonkyung and Boutilier, Craig and Abbeel, Pieter and Ghavamzadeh, Mohammad and Lee, Kangwook and Lee, Kimin},
  journal={Advances in Neural Information Processing Systems},
  volume={36},
  pages={79858--79885},
  year={2023}
}

@inproceedings{black2024training,
    title={Training Diffusion Models with Reinforcement Learning},
    author={Kevin Black and Michael Janner and Yilun Du and Ilya Kostrikov and Sergey Levine},
    booktitle={The Twelfth International Conference on Learning Representations},
    year={2024},
    url={https://openreview.net/forum?id=YCWjhGrJFD}
}

@inproceedings{wallace2024diffusion,
  title={Diffusion model alignment using direct preference optimization},
  author={Wallace, Bram and Dang, Meihua and Rafailov, Rafael and Zhou, Linqi and Lou, Aaron and Purushwalkam, Senthil and Ermon, Stefano and Xiong, Caiming and Joty, Shafiq and Naik, Nikhil},
  booktitle={Proceedings of the IEEE/CVF Conference on Computer Vision and Pattern Recognition},
  pages={8228--8238},
  year={2024}
}

@inproceedings{tevet2025closd,
  title={{CL}o{SD}: Closing the Loop between Simulation and Diffusion for multi-task character control},
  author={Guy Tevet and Sigal Raab and Setareh Cohan and Daniele Reda and Zhengyi Luo and Xue Bin Peng and Amit Haim Bermano and Michiel van de Panne},
  booktitle={The Thirteenth International Conference on Learning Representations},
  year={2025},
  url={https://openreview.net/forum?id=pZISppZSTv}
}

@inproceedings{serifi2024robot,
  title={Robot motion diffusion model: Motion generation for robotic characters},
  author={Serifi, Agon and Grandia, Ruben and Knoop, Espen and Gross, Markus and B{\"a}cher, Moritz},
  booktitle={SIGGRAPH asia 2024 conference papers},
  pages={1--9},
  year={2024}
}

@inproceedings{xu2025parc,
  title={Parc: Physics-based augmentation with reinforcement learning for character controllers},
  author={Xu, Michael and Shi, Yi and Yin, KangKang and Peng, Xue Bin},
  booktitle={Proceedings of the Special Interest Group on Computer Graphics and Interactive Techniques Conference Conference Papers},
  pages={1--11},
  year={2025}
}

@article{schulman2017proximal,
  title={Proximal policy optimization algorithms},
  author={Schulman, John and Wolski, Filip and Dhariwal, Prafulla and Radford, Alec and Klimov, Oleg},
  journal={arXiv preprint arXiv:1707.06347},
  year={2017}
}

@inproceedings{xu2023interdiff,
  title={Interdiff: Generating 3d human-object interactions with physics-informed diffusion},
  author={Xu, Sirui and Li, Zhengyuan and Wang, Yu-Xiong and Gui, Liang-Yan},
  booktitle={Proceedings of the IEEE/CVF International Conference on Computer Vision},
  pages={14928--14940},
  year={2023}
}

@inproceedings{zhang2025diffgrasp,
  title={Diffgrasp: Whole-body grasping synthesis guided by object motion using a diffusion model},
  author={Zhang, Yonghao and He, Qiang and Wan, Yanguang and Zhang, Yinda and Deng, Xiaoming and Ma, Cuixia and Wang, Hongan},
  booktitle={Proceedings of the AAAI Conference on Artificial Intelligence},
  volume={39},
  number={10},
  pages={10320--10328},
  year={2025}
}

@inproceedings{xu2025intermimic,
  title={Intermimic: Towards universal whole-body control for physics-based human-object interactions},
  author={Xu, Sirui and Ling, Hung Yu and Wang, Yu-Xiong and Gui, Liang-Yan},
  booktitle={Proceedings of the Computer Vision and Pattern Recognition Conference},
  pages={12266--12277},
  year={2025}
}

@article{ren2023insactor,
  title={Insactor: Instruction-driven physics-based characters},
  author={Ren, Jiawei and Zhang, Mingyuan and Yu, Cunjun and Ma, Xiao and Pan, Liang and Liu, Ziwei},
  journal={Advances in Neural Information Processing Systems},
  year={2023}
}

@inproceedings{yuan2023physdiff,
  title={Physdiff: Physics-guided human motion diffusion model},
  author={Yuan, Ye and Song, Jiaming and Iqbal, Umar and Vahdat, Arash and Kautz, Jan},
  booktitle={IEEE/CVF International Conference on Computer Vision},
  year={2023}
}

@inproceedings{zhao2025dartcontrol,
    title={DartControl: A Diffusion-Based Autoregressive Motion Model for Real-Time Text-Driven Motion Control},
    author={Kaifeng Zhao and Gen Li and Siyu Tang},
    booktitle={The Thirteenth International Conference on Learning Representations},
    year={2025},
    url={https://openreview.net/forum?id=XNA3Mnnbvb}
}

@inproceedings{luo2023perpetual,
  title={Perpetual humanoid control for real-time simulated avatars},
  author={Luo, Zhengyi and Cao, Jinkun and Kitani, Kris and Xu, Weipeng and others},
  booktitle={Proceedings of the IEEE/CVF International Conference on Computer Vision},
  pages={10895--10904},
  year={2023}
}

@article{loper2015smpl,
  title={SMPL: a skinned multi-person linear model},
  author={Loper, Matthew and Mahmood, Naureen and Romero, Javier and Pons-Moll, Gerard and Black, Michael J},
  journal={ACM Transactions On Graphics},
  volume={34},
  number={6},
  pages={1--16},
  year={2015}
}

@inproceedings{han2025reindiffuse,
  title={Reindiffuse: Crafting physically plausible motions with reinforced diffusion model},
  author={Han, Gaoge and Liang, Mingjiang and Tang, Jinglei and Cheng, Yongkang and Liu, Wei and Huang, Shaoli},
  booktitle={2025 IEEE/CVF Winter Conference on Applications of Computer Vision (WACV)},
  pages={2218--2227},
  year={2025},
  organization={IEEE}
}

@article{li2023object,
  title={Object motion guided human motion synthesis},
  author={Li, Jiaman and Wu, Jiajun and Liu, C Karen},
  journal={ACM Transactions on Graphics (TOG)},
  volume={42},
  number={6},
  pages={1--11},
  year={2023},
  publisher={ACM New York, NY, USA}
}

@inproceedings{guo2022generating,
  title={Generating diverse and natural 3d human motions from text},
  author={Guo, Chuan and Zou, Shihao and Zuo, Xinxin and Wang, Sen and Ji, Wei and Li, Xingyu and Cheng, Li},
  booktitle={Proceedings of the IEEE/CVF conference on computer vision and pattern recognition},
  pages={5152--5161},
  year={2022}
}

@inproceedings{barquero2024seamless,
  title={Seamless human motion composition with blended positional encodings},
  author={Barquero, German and Escalera, Sergio and Palmero, Cristina},
  booktitle={Proceedings of the IEEE/CVF Conference on Computer Vision and Pattern Recognition},
  pages={457--469},
  year={2024}
}

@inproceedings{makoviychuk2021isaac,
    title={Isaac Gym: High Performance {GPU} Based Physics Simulation For Robot Learning},
    author={Viktor Makoviychuk and Lukasz Wawrzyniak and Yunrong Guo and Michelle Lu and Kier Storey and Miles Macklin and David Hoeller and Nikita Rudin and Arthur Allshire and Ankur Handa and Gavriel State},
    booktitle={Thirty-fifth Conference on Neural Information Processing Systems Datasets and Benchmarks Track (Round 2)},
    year={2021}
}

@inproceedings{qi2017pointnet,
  title={Pointnet: Deep learning on point sets for 3d classification and segmentation},
  author={Qi, Charles R and Su, Hao and Mo, Kaichun and Guibas, Leonidas J},
  booktitle={Proceedings of the IEEE conference on computer vision and pattern recognition},
  pages={652--660},
  year={2017}
}

@inproceedings{mahmood2019amass,
  title={AMASS: Archive of motion capture as surface shapes},
  author={Mahmood, Naureen and Ghorbani, Nima and Troje, Nikolaus F and Pons-Moll, Gerard and Black, Michael J},
  booktitle={IEEE/CVF International Conference on Computer Vision},
  year={2019}
}

@article{vaswani2017attention,
  title={Attention is all you need},
  author={Vaswani, Ashish and Shazeer, Noam and Parmar, Niki and Uszkoreit, Jakob and Jones, Llion and Gomez, Aidan N and Kaiser, {\L}ukasz and Polosukhin, Illia},
  journal={Advances in neural information processing systems},
  volume={30},
  year={2017}
}

@inproceedings{Zhang2024LargeMM,
  title={Large Motion Model for Unified Multi-Modal Motion Generation},
  author={Mingyuan Zhang and Daisheng Jin and Chenyang Gu and Fangzhou Hong and Zhongang Cai and Jingfang Huang and Chongzhi Zhang and Xinying Guo and Lei Yang and Ying He and Ziwei Liu},
  booktitle={European Conference on Computer Vision},
  year={2024},
  url={https://api.semanticscholar.org/CorpusID:268856760}
}

@inproceedings{zhang2023remodiffuse,
  title={Remodiffuse: Retrieval-augmented motion diffusion model},
  author={Zhang, Mingyuan and Guo, Xinying and Pan, Liang and Cai, Zhongang and Hong, Fangzhou and Li, Huirong and Yang, Lei and Liu, Ziwei},
  booktitle={Proceedings of the IEEE/CVF International Conference on Computer Vision},
  pages={364--373},
  year={2023}
}

@article{zhang2024motiondiffuse,
  title={Motiondiffuse: Text-driven human motion generation with diffusion model},
  author={Zhang, Mingyuan and Cai, Zhongang and Pan, Liang and Hong, Fangzhou and Guo, Xinying and Yang, Lei and Liu, Ziwei},
  journal={IEEE transactions on pattern analysis and machine intelligence},
  volume={46},
  number={6},
  pages={4115--4128},
  year={2024},
  publisher={IEEE}
}

@inproceedings{rombach2022high,
  title={High-resolution image synthesis with latent diffusion models},
  author={Rombach, Robin and Blattmann, Andreas and Lorenz, Dominik and Esser, Patrick and Ommer, Bj{\"o}rn},
  booktitle={IEEE/CVF Conference on Computer Vision and Pattern Recognition},
  year={2022}
}

@article{yue2025rl,
  title={RL from Physical Feedback: Aligning Large Motion Models with Humanoid Control},
  author={Yue, Junpeng and Wang, Zepeng and Wang, Yuxuan and Zeng, Weishuai and Wang, Jiangxing and Xu, Xinrun and Zhang, Yu and Zheng, Sipeng and Ding, Ziluo and Lu, Zongqing},
  journal={arXiv preprint arXiv:2506.12769},
  year={2025}
}

@inproceedings{ren2025diffusion,
  title={Diffusion policy policy optimization},
  author={Ren, Allen and Lidard, Justin and Ankile, Lars and Simeonov, Anthony and Agrawal, Pulkit and Majumdar, Anirudha and Burchfiel, Benjamin and Dai, Hongkai and Simchowitz, Max},
  booktitle={International Conference on Learning Representations},
  volume={2025},
  pages={77288--77329},
  year={2025}
}

@inproceedings{lim2026bric,
  title={BRIC: Bridging Kinematic Plans and Physical Control at Test Time},
  author={Lim, Dohun and Kim, Minji and Lim, Jaewoon and Kim, Sungchan},
  booktitle={Proceedings of the AAAI Conference on Artificial Intelligence},
  volume={40},
  number={28},
  pages={23505--23513},
  year={2026}
}

@article{tevet2022human,
  title={Human motion diffusion model},
  author={Tevet, Guy and Raab, Sigal and Gordon, Brian and Shafir, Yonatan and Cohen-Or, Daniel and Bermano, Amit H},
  journal={arXiv preprint arXiv:2209.14916},
  year={2022}
}

@article{ho2020denoising,
  title={Denoising diffusion probabilistic models},
  author={Ho, Jonathan and Jain, Ajay and Abbeel, Pieter},
  journal={Advances in neural information processing systems},
  volume={33},
  pages={6840--6851},
  year={2020}
}

@article{ding2026genpo,
  title={Genpo: Generative diffusion models meet on-policy reinforcement learning},
  author={Ding, Shutong and Hu, Ke and Zhong, Shan and Luo, Haoyang and Zhang, Weinan and Wang, Jingya and Wang, Jun and Shi, Ye},
  journal={Advances in neural information processing systems},
  volume={38},
  pages={130443--130474},
  year={2026}
}

@article{li2026reinforcement,
  title={Reinforcement learning with action chunking},
  author={Li, Qiyang and Zhou, Zhiyuan Paul and Levine, Sergey},
  journal={Advances in Neural Information Processing Systems},
  volume={38},
  pages={55518--55553},
  year={2026}
}

@article{zhang2026physmodpo,
  title={PhysMoDPO: Physically-Plausible Humanoid Motion with Preference Optimization},
  author={Zhang, Yangsong and Muraleedharan, Anujith and Akizhanov, Rikhat and Butt, Abdul Ahad and Varol, G{\"u}l and Fua, Pascal and Pizzati, Fabio and Laptev, Ivan},
  journal={arXiv preprint arXiv:2603.13228},
  year={2026}
}

@article{peng2018deepmimic,
  title={Deepmimic: Example-guided deep reinforcement learning of physics-based character skills},
  author={Peng, Xue Bin and Abbeel, Pieter and Levine, Sergey and Van de Panne, Michiel},
  journal={ACM Transactions On Graphics (TOG)},
  volume={37},
  number={4},
  pages={1--14},
  year={2018},
  publisher={ACM New York, NY, USA}
}

@article{shao2024deepseekmath,
  title={Deepseekmath: Pushing the limits of mathematical reasoning in open language models},
  author={Shao, Zhihong and Wang, Peiyi and Zhu, Qihao and Xu, Runxin and Song, Junxiao and Bi, Xiao and Zhang, Haowei and Zhang, Mingchuan and Li, YK and Wu, Yang and others},
  journal={arXiv preprint arXiv:2402.03300},
  year={2024}
}

@inproceedings{mcallister2026flow,
  title={Flow matching policy gradients},
  author={McAllister, David and Ge, Songwei and Yi, Brent and Kim, Chung Min and Weber, Ethan and Choi, Hongsuk and Feng, Haiwen and Kanazawa, Angjoo},
  booktitle={International Conference on Learning Representations},
  volume={2026},
  pages={36352--36372},
  year={2026}
}

@article{zhang2026reinflow,
  title={Reinflow: Fine-tuning flow matching policy with online reinforcement learning},
  author={Zhang, Tonghe and Yu, Chao and Su, Sichang and Wang, Yu},
  journal={Advances in Neural Information Processing Systems},
  volume={38},
  pages={106282--106319},
  year={2026}
}

@INPROCEEDINGS{Pinto-RSS-18, 
    AUTHOR    = {Lerrel Pinto AND Marcin Andrychowicz AND Peter Welinder AND Wojciech Zaremba AND Pieter Abbeel}, 
    TITLE     = {Asymmetric Actor Critic for Image-Based Robot Learning}, 
    BOOKTITLE = {Proceedings of Robotics: Science and Systems}, 
    YEAR      = {2018}, 
    ADDRESS   = {Pittsburgh, Pennsylvania}, 
    MONTH     = {June}, 
    DOI       = {10.15607/RSS.2018.XIV.008} 
}

@article{bao2026phygile,
  title={Phygile: Physics-prefix guided motion generation for agile general humanoid motion tracking},
  author={Bao, Jiacheng and Yang, Haoran and Xin, Yucheng and Liu, Junhong and Xu, Yuecheng and Liang, Han and Han, Pengfei and Ma, Xiaoguang and Wang, Dong and Zhao, Bin},
  journal={arXiv preprint arXiv:2603.19305},
  year={2026}
}

@article{gu2026refine,
  title={REFINE-DP: Diffusion policy fine-tuning for humanoid loco-manipulation via reinforcement learning},
  author={Gu, Zhaoyuan and Chen, Yipu and Chai, Zimeng and Cueva, Alfred and Nguyen, Thong and Wu, Yifan and Xue, Huishu and Kim, Minji and Legene, Isaac and Liu, Fukang and others},
  journal={IEEE Robotics and Automation Letters},
  year={2026},
  publisher={IEEE}
}

@inproceedings{song2021denoising,
    title={Denoising Diffusion Implicit Models},
    author={Jiaming Song and Chenlin Meng and Stefano Ermon},
    booktitle={International Conference on Learning Representations},
    year={2021},
    url={https://openreview.net/forum?id=St1giarCHLP}
}

@article{sutton1999between,
  title={Between MDPs and semi-MDPs: A framework for temporal abstraction in reinforcement learning},
  author={Sutton, Richard S and Precup, Doina and Singh, Satinder},
  journal={Artificial intelligence},
  volume={112},
  number={1-2},
  pages={181--211},
  year={1999},
  publisher={Elsevier}
}

@inproceedings{prokudin2019efficient,
  title={Efficient learning on point clouds with basis point sets},
  author={Prokudin, Sergey and Lassner, Christoph and Romero, Javier},
  booktitle={2019 IEEE/CVF International Conference on Computer Vision Workshop (ICCVW)},
  pages={3072--3081},
  year={2019},
  organization={IEEE}
}

@article{amodei2016concrete,
  title={Concrete problems in AI safety},
  author={Amodei, Dario and Olah, Chris and Steinhardt, Jacob and Christiano, Paul and Schulman, John and Man{\'e}, Dan},
  journal={arXiv preprint arXiv:1606.06565},
  year={2016}
}
}


\end{document}